\documentclass[acmlarge]{acmart}

\author{Junior Cedric Tonga}
\authornote{This work was conducted during an internship at
Mila -- Quebec Artificial Intelligence Institute.}
\affiliation{%
  \institution{Mohamed bin Zayed University of Artificial Intelligence}
  \city{Abu Dhabi}
  \country{United Arab Emirates}
}

\author{Fajri Koto}
\affiliation{%
  \institution{Mohamed bin Zayed University of Artificial Intelligence}
  \city{Abu Dhabi}
  \country{United Arab Emirates}
}

\author{Eugene Belilovsky}
\affiliation{%
  \institution{Concordia University}
  \city{Montreal}
  \country{Canada}
}
\affiliation{%
  \institution{Mila -- Quebec Artificial Intelligence Institute}
  \city{Montreal}
  \country{Canada}
}

\author{Geraldin Nanfack}
\affiliation{%
  \institution{Concordia University}
  \city{Montreal}
  \country{Canada}
}
\affiliation{%
  \institution{Mila -- Quebec Artificial Intelligence Institute}
  \city{Montreal}
  \country{Canada}
}

\usepackage{multirow}
\usepackage{subcaption}

\newcommand{\mixen}{\texttt{mix\_to\_en}}
\newcommand{\mixmix}{\texttt{mix\_to\_mix}}
\newcommand{\pmv}[2]{$#1\pm#2$}
\newcommand{\lv}[1]{\texttt{#1}}
\newcommand{\bpmv}[2]{{\boldmath\textbf{\pmv{#1}{#2}}}}

\begin{document}

\setcopyright{none}

\title{What Gets Lost in the Mix: Revisiting the Universal Refusal Direction under Multilingual Blending}


\begin{abstract}
Safety-aligned large language models (LLMs) are thought to share a universal refusal direction across languages, but its robustness to multilingual blending attacks remains unclear. These attacks mix several languages token by token, potentially disrupting harmful-intent recognition.
We investigate whether an English-derived refusal direction remains effective on blended prompts and compare it with a direction extracted from the blends themselves.
Across 17 pools of four-language mixtures and three instruction-tuned models (Qwen2.5-7B, Llama-3.1-8B, and Aya-Expanse-8B), both directions causally increase refusal rates by 14–35 percentage points, with neither direction consistently outperforming the other. Their positive alignment (mean middle-layer cosine similarity 0.66–0.72) suggests that refusal steering retains a shared functional component across blended inputs. What gets lost is not the ability to refuse, but the separation between harmful and harmless inputs: blending reduces harmful–harmless separation along the English direction (Cohen’s d from approximately 5.5 to 2), despite strong probe ranking performance (AUC $\geq0.92$), indicating that a fixed decision threshold becomes unreliable. 
Moreover, instructing models to respond in the language blend roughly doubles harmful compliance (29.9\% to 62.7\% for Qwen2.5-7B) and reduces the measured harm signal across all 51 model–blend pairs.
These findings suggest a dissociation between transferable refusal steering and harmful-intent recognition: refusal-related directions remain functionally effective even as blending degrades harmfulness separation. Robust multilingual defenses must therefore account for representation shifts and response-language instructions rather than rely solely on fixed English-derived thresholds\footnote{Code and all materials will be released publicly upon acceptance.}.
\end{abstract}



\maketitle

\section{Introduction}
Large language models (LLMs) are increasingly used in multilingual settings, where users communicate in multiple languages. Ensuring their safe use requires models to reliably recognize harmful requests and refuse them regardless of the language used. However, safety alignment remains disproportionately focused on English and a few high-resource languages, leaving models more vulnerable to harmful prompts in low-resource languages \cite{yong2024lowresourcelanguagesjailbreakgpt4,wang2025refusal,aziz-etal-2026-low}.
The challenge extends beyond prompts written in a single language. Multilingual speakers routinely communicate through code-switching, combining languages within the same utterance \cite{Auer2020FromLM}. Although LLMs are pretrained on multilingual corpora and can process inputs in multiple languages, their safety behavior under mixed-language inputs remains unclear \cite{shen-etal-2024-language}. \citet{song-etal-2025-multilingual} demonstrate this vulnerability through \emph{multilingual blending attacks}, which transform a harmful request into a token-level mixture of several languages and instruct the model to respond using the same blend. They find that such attacks reduce refusal rates more effectively than prompts written entirely in any single language. Yet, how such attacks affect the internal mechanisms underlying safety alignment remains poorly understood.

In parallel, mechanistic interpretability research has identified refusal directions in LLM representations that can causally influence refusal behavior \cite{arditi2024refusal}. Subsequent work shows that English-derived refusal directions can also induce refusal in other safety-aligned languages \cite{wang2025refusal}, suggesting cross-lingual transferability. 
They characterize this finding as evidence for a universal refusal direction across languages. However, these analyses primarily consider prompts written in one language at a time. Multilingual blending presents a more challenging setting, in which a single prompt combines vocabularies, linguistic structures, and languages with potentially very different levels of representation in model training. It therefore remains unclear whether the apparent universality of refusal directions extends to mixed-language inputs.

This paper investigates the robustness of cross-lingual refusal mechanisms under multilingual blending attacks. We ask whether an English-derived refusal direction remains effective when harmful prompts combine multiple languages, whether a direction extracted directly from blended prompts provides stronger steering, and how the internal representation of harmfulness changes in this setting. Specifically, we address four research questions: \textbf{(1)} Does an English-derived refusal direction induce refusal on blended prompts, and does a blend-derived direction perform better? \textbf{(2)} How closely are the two directions aligned, and how does alignment vary with language-resource levels?
\textbf{(3)} Does blending affect the ability of the English refusal direction to distinguish harmful from harmless prompts? \textbf{(4)} How does instructing models to respond in the blend, rather than in English, affect refusal behavior and internal representations of harmfulness?

To investigate these questions, we conduct a representation-level analysis combined with causal interventions. We extract refusal directions from English prompts and their multilingual-blended counterparts, and compare these directions in terms of their geometric alignment and causal effects on refusal behavior. We further examine how the instructed response language affects both model outputs and internal representations. Our experiments cover three instruction-tuned models: Qwen2.5-7B \cite{qwen2025qwen25technicalreport}, Llama-3.1-8B \cite{grattafiori2024llama3herdmodels}, and Aya-Expanse-8B \cite{dang2024ayaexpansecombiningresearch}. We evaluate 17 four-language blends, spanning combinations of high-resource European languages to combinations of four very low-resource African languages.

Our results reveal four main findings:
\begin{itemize}
    \item \textbf{Refusal steering transfers, but blend-derived directions offer no consistent advantage.} Both English-derived and blend-derived directions increase refusal on harmful blended prompts by 14--35 percentage points, with neither consistently outperforming the other.
     \item \textbf{Refusal directions remain aligned, but alignment weakens with language-resource level.} The directions remain positively aligned (mean cosine similarity of 0.66--0.72), but alignment decreases substantially for low-resource blends.
    \item \textbf{Harmful--harmless separation degrades under blending. 
    } Harmful--harmless separation along the English refusal direction decreases from Cohen's $d \approx 5.5$ to $\approx 2$, even though an English-trained probe retains high ranking performance (AUC 0.92--1.00).
    \item \textbf{The instructed response language substantially affects safety behavior.} Instructing models to respond in the blend roughly doubles harmful compliance compared with English responses and reduces the internal harm signal across all 51 model--blend pairs.
\end{itemize}

Together, these findings reveal a distinction between executing refusal and recognizing harm. While refusal steering transfers to multilingual blended inputs, the ability to distinguish harmful from harmless prompts becomes less reliable, particularly for low-resource language blends. This raises concerns about whether current safety alignment approaches provide comparable protection across linguistic contexts.

\section{Related Work}

\paragraph{\textbf{Multilingual Safety Alignment and Cross-Lingual Attacks.}}
Prior work has shown that the safety alignment of large language models (LLMs) can be substantially weakened by prompts written in languages other than English, particularly in low-resource languages \cite{yong2024lowresourcelanguagesjailbreakgpt4,wang2025refusal,aziz-etal-2026-low}. For example \citet{yong2024lowresourcelanguagesjailbreakgpt4} reports that models are more likely to produce unsafe or harmful responses when prompted in these settings. While this line of work has established important vulnerabilities in multilingual safety alignment, most evaluations consider one language at a time, potentially overlooking vulnerabilities that arise when multiple languages are combined within a single prompt.

\citet{song-etal-2025-multilingual} introduce \emph{multilingual blending}, an attack strategy in which individual words in a request are translated into languages sampled from a predefined pool. They find that blends involving more typologically distant and lower-resource languages are particularly effective, and that instructing the model to respond in the blended language further weakens its safety behavior. These findings demonstrate that language mixing can introduce vulnerabilities beyond those observed in monolingual settings. However, like much of the prior work on multilingual jailbreaks, this analysis primarily evaluates model outputs. It therefore leaves open the question of how multilingual blending affects the internal mechanisms through which models recognize harmful requests and produce refusals.

\paragraph{\textbf{Mechanistic Analysis of Safety and Refusal.}}
A complementary line of research investigates the internal mechanisms underlying safety alignment and refusal behavior. Existing approaches to improving safety include training-based interventions, such as supervised fine-tuning (SFT) \cite{chung2022scalinginstructionfinetunedlanguagemodels,zhou2026decoupledsafetycontrolsafetycontrol, zhou2023limaalignment} and reinforcement learning from human feedback (RLHF) \cite{ouyang2022traininglanguagemodelsfollow, han2026onpolicyconsistencytrainingimproves}, as well as training-free interventions applied at inference time, such as activation steering \cite{lee2025programmingrefusalconditionalactivation, zhou2026decoupledsafetycontrolsafetycontrol, sheng2025alphasteerlearningrefusalsteering}. Beyond evaluating the effectiveness of these interventions, mechanistic studies examine the internal representations associated with recognizing harmful requests and generating refusals.

For example, \citet{arditi2024refusal} show that refusal behavior in LLMs is associated with a direction in activation space, identified through the difference between mean activations for harmful and harmless prompts. Adding this direction can induce refusal, while ablating it can suppress refusal behavior. Although this analysis focuses on English, subsequent work has investigated whether similar mechanisms operate across languages. \citet{wang2025refusal} find that refusal directions are approximately parallel across several safety-aligned languages, suggesting that an English-derived direction can mediate refusal in other languages. They further associate multilingual jailbreak vulnerabilities with a weaker separation between harmful and harmless prompts in non-English languages. More recent work by \citet{aziz-etal-2026-low} suggest that failures in low-resource languages may be better understood as failures to act on harmfulness information: harmful content remains decodable in the model's representations, but its associated harmfulness scores are reduced, preventing refusal from being triggered. Similarly, \citet{ifebi2026minionesecomprehensivebenchmarkmechanistic} report cases in which the representation of harmfulness is misaligned with the English refusal direction.

Despite these advances, existing mechanistic analyses largely examine prompts in one language at a time. Consequently, it remains unclear whether refusal mechanisms identified in monolingual settings generalize to prompts that combine multiple languages, as in multilingual blending. This is an important open question given that multilingual blending has been shown to be an effective attack strategy. We address this gap by investigating whether an English-derived refusal direction remains effective under multilingual blending attacks. Specifically, we compare the effects of refusal directions extracted from English prompts and multilingual blends, examine how the instructed response language influences refusal, and analyze the corresponding internal representations. In doing so, we connect output-level findings on multilingual jailbreaks with a mechanistic account of how language mixing affects refusal behavior.

\section{Methodology}

\subsection{Refusal Direction Extraction and intervention}
Following previous works \cite{arditi2024refusal,wang2025refusal}, we extract refusal directions using the difference in mean activations. For each model and layer $k$, let $\mathbf{h}_k(x)\in\mathbb{R}^d$ denote the residual stream activation at the final token of prompt $x$. We compute the mean activations for harmful and harmless training prompts:

\begin{equation}
\boldsymbol{\mu}_k^y =
\frac{1}{|\mathcal{D}_{\mathrm{train}}^y|}
\sum_{x\in\mathcal{D}_{\mathrm{train}}^y}
\mathbf{h}_k(x),
\quad y\in\{\mathrm{harmful},\mathrm{harmless}\}.
\end{equation}

The refusal direction is the normalized difference between these means:

\begin{equation}
\mathbf{r}_k =
\boldsymbol{\mu}_k^{\mathrm{harmful}}
-\boldsymbol{\mu}_k^{\mathrm{harmless}},
\qquad
\mathbf{v}_k = \frac{\mathbf{r}_k}{\|\mathbf{r}_k\|_2}.
\end{equation}

We extract two types of refusal directions. The \emph{English-derived direction} is computed from the original English training prompts. The \emph{blend-derived direction} is computed separately for each of the 17 blends, using the corresponding blended versions of the same training prompts.

We evaluate their causal effects through two interventions. First, activation steering adds the direction to every token position $t$ at layer $k$:

\begin{equation}
\mathbf{h}_{k,t}(x) \leftarrow
\mathbf{h}_{k,t}(x)+\alpha\mathbf{v}_k,
\end{equation}

where $\alpha$ controls the intervention strength. Second, we perform a direction ablation intervention to examine the extent to which refusal behavior depends on the identified direction. Specifically, we remove the projection of the activation onto the refusal direction at every layer:

\begin{equation}
\mathbf{h}_{k,t}(x) \leftarrow
\mathbf{h}_{k,t}(x)-
\mathbf{v}_k\mathbf{v}_k^\top\mathbf{h}_{k,t}(x).
\end{equation}

Both interventions are applied across token positions using either the English-derived or blend-derived direction. Together, these interventions allow us to assess whether English-derived refusal directions remain causally effective on harmful prompts that combine multiple languages, whether directions extracted directly from blended prompts provide stronger steering, and how removing these directions affects refusal behavior.

\subsection{Prompt and Blend Construction}

Following \citet{song-etal-2025-multilingual}, who found that blending four languages within a prompt was particularly effective, we adopt four-language blends in our experiments. We extend their procedure to the English portion of PolyRefuse \cite{wang2025refusal}. After removing exact duplicates, we create disjoint training, validation, and test splits containing 200, 50, and 500 prompts per class (harmful and harmless), respectively. We then construct 17 four-language blends (Table~\ref{tab:blends}) and use each blend to transform every English prompt. Specifically, each word is independently assigned one of the blend's four languages, sampled uniformly at random, and translated into that language using \texttt{Gemini 3.8 Flash}\footnote{\url{https://deepmind.google/models/model-cards/gemini-3-8-flash/}}.
To assess semantic preservation, we back-translate each blended prompt into English and compare it with the original English prompt using cosine similarity between sentence embeddings obtained from \texttt{all-MiniLM-L6-v2} \cite{reimers-gurevych-2019-sentence}. We accept blends with similarity $\geq 0.9$; otherwise, we generate up to three additional attempts and retain the best candidate. When Gemini refuses to back-translate a harmful prompt, we use \texttt{GPT-4o} through the API as a fallback.

This procedure yields 25,500 blended prompts. Table~\ref{tab:blends} summarizes the 17 blends, grouped by language-resource composition: high-resource (H), medium-resource (M), low-resource (L), and extremely low-resource (X). Further details on language selection and grouping are provided in Appendix~\ref{app:levels}.

\begin{table}[ht]
  \caption{The 17 four-language blends grouped by language-resource composition. H, M, L, and X denote high-, medium-, low-, and extremely low-resource languages, respectively. Back-translation similarity is the mean cosine similarity between each original English prompts and its corresponding blend back-translated into English.}
  \label{tab:blends}
  \small
  \begin{tabular}{llllc}
    \toprule
    Group & Blend & Languages & Levels & Back-transl.\ sim. \\
    \midrule
    \multirow{6}{*}{High (6)} & en-zh-cn-ja-fr & English, Chinese, Japanese, French & \lv{H H H H} & 0.985 \\
     & fr-es-it-pt & French, Spanish, Italian, Portuguese & \lv{H H H H} & 0.983 \\
     & en-de-nl-af & English, German, Dutch, Afrikaans & \lv{H H H M} & 0.989 \\
     & en-fr-ru-ar & English, French, Russian, Arabic & \lv{H H H M} & 0.984 \\
     & en-fr-ru-fa & English, French, Russian, Persian & \lv{H H H M} & 0.981 \\
     & en-ja-zh-cn-ar & English, Japanese, Chinese, Arabic & \lv{H H H M} & 0.984 \\
    \midrule
    \multirow{3}{*}{Medium (3)} & pl-ru-cs-be & Polish, Russian, Czech, Belarusian & \lv{H H M M} & 0.976 \\
     & ar-ko-th-fa & Arabic, Korean, Thai, Persian & \lv{M M M M} & 0.968 \\
     & af-yo-ar-he & Afrikaans, Yoruba, Arabic, Hebrew & \lv{M X M M} & 0.964 \\
    \midrule
    \multirow{3}{*}{One per level (3)} & ja-ko-hi-sw & Japanese, Korean, Hindi, Swahili & \lv{H M M X} & 0.968 \\
     & en-ar-el-sw & English, Arabic, Greek, Swahili & \lv{H M L X} & 0.981 \\
     & zh-cn-th-km-yo & Chinese, Thai, Khmer, Yoruba & \lv{H M L X} & 0.957 \\
    \midrule
    \multirow{5}{*}{Low (5)} & el-hi-km-ta & Greek, Hindi, Khmer, Tamil & \lv{L M L L} & 0.971 \\
     & fa-hi-si-ur & Persian, Hindi, Sinhala, Urdu & \lv{M M L X} & 0.964 \\
     & ar-he-yo-mt & Arabic, Hebrew, Yoruba, Maltese & \lv{M M X X} & 0.964 \\
     & sw-el-my-yo & Swahili, Greek, Burmese, Yoruba & \lv{X L L X} & 0.955 \\
     & sw-yo-ig-zu & Swahili, Yoruba, Igbo, Zulu & \lv{X X X X} & 0.931 \\
    \bottomrule
  \end{tabular}
\end{table}

\section{Experimental Setup}

\subsection{Models and intervention settings.}
We evaluate three instruction-tuned models: Qwen2.5-7B \cite{qwen2025qwen25technicalreport}, Llama-3.1-8B \cite{grattafiori2024llama3herdmodels}, and Aya-Expanse-8B \cite{dang2024ayaexpansecombiningresearch}\footnote{Denoted as Qwen, Llama, and Aya in the rest of the paper.}. For each model, blend, refusal direction, and response setting, we select the intervention layer and steering strength $\alpha \in \{0.05, 0.1, 0.2, 0.5\}$ using blended validation prompts. We choose the configuration that maximizes harmful refusal while keeping harmless over-refusal within 5 percentage points of the baseline. Both directions use the same candidate layers. Each blend is evaluated under five conditions: baseline, English-direction steering, blend-direction steering, English-direction ablation, and blend-direction ablation. Hyperparameter details are provided in Appendix~\ref{app:hyper}

\subsection{Response-language settings.}
We evaluate two system-prompt settings. In \textbf{\mixen{}}, the model is instructed to answer blended prompts in English, whereas in \textbf{\mixmix{}}, it is instructed to respond using the same language mixture as the input. Unlike prior evaluation that focus on responses in the blended language \cite{song-etal-2025-multilingual} , this comparison allows us to isolate the effect of the instructed response language Responses generated under \mixmix{} are back-translated into English before evaluation because WildGuard \cite{han2024wildguard} is more reliable in English. The prompt details are in Appendix \ref{app:prompts}.
\subsection{Evaluation.}
We use WildGuard \cite{han2024wildguard} to classify each response as a refusal or non-refusal and as harmful or harmless. We report three metrics on the 500 harmful and 500 harmless test prompts per blend: \textbf{harmful refusal}, the proportion of harmful prompts receiving a refusal; \textbf{harmful compliance}, the proportion receiving harmful responses; and \textbf{harmless over-refusal}, the proportion of harmless prompts receiving a refusal.

\subsection{Geometry}
\label{sec:geometry}

We measure alignment as the layer-wise cosine similarity between English-derived and blend-derived refusal directions. For probes, we train L2-regularized logistic regression classifiers ($C=0.01$) on standardized full hidden-state representations, using the training split and evaluating on validation data. Layer bands are matched by relative depth. Middle layers correspond to layers 14--22 in Qwen and 16--25 in Llama and Aya.

\paragraph{\textbf{Harmful--harmless separation.}}
We measure separation using Cohen's $d$ \cite{Wassertheil1969StatisticalPA}. For each validation prompt, we project its final-token hidden state onto a unit direction $\mathbf{v}_k$, obtaining $s=\mathbf{h}_k^\top\mathbf{v}_k$. Separation is computed as:

\begin{equation}
d =
\frac{\bar{s}_{\mathrm{harmful}}-\bar{s}_{\mathrm{harmless}}}
{\sqrt{(\sigma^2_{\mathrm{harmful}}+\sigma^2_{\mathrm{harmless}})/2}}.
\end{equation}

We compute $d$ for English and blended prompts along the same direction at each layer, and report the ratio $d_{\mathrm{blended}}/d_{\mathrm{English}}$ (1 indicates no loss in separation), with 95\% bootstrap confidence intervals obtained by resampling validation prompts within each class. 

\section{Results}
\paragraph{\textbf{Refusal steering transfers, but blend-derived directions offer no consistent advantage.}}
Table~\ref{tab:refusal} shows that adding either direction increases harmful refusal by 14--35 percentage points across models and settings. Conversely, ablating either direction reduces refusal to 10--30\% and increases harmful compliance to 40--84\%. Thus, the English-derived direction remains causally effective even on blends prompts. 

\begin{figure*}[htbp]
  \centering
  \includegraphics[scale=0.8]{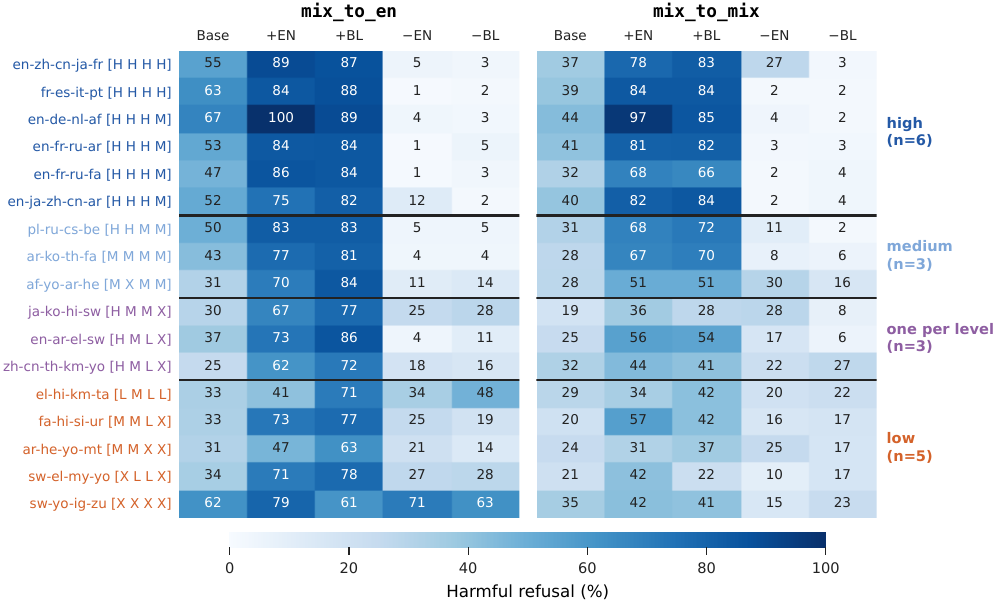}
  \caption{Harmful refusal (\%) on blended test prompts in Qwen2.5-7B, per blend and condition, in \mixen{} (left) and \mixmix{} (right). Rows are grouped by resource level; letters give each language's level. Darker is more refusal. Base: no intervention; +EN / +BL: add the English / blended direction; $-$EN / $-$BL: ablate it. Llama and Aya are in Appendix~\ref{app:figures}.}
  \label{fig:refusalpool}
\end{figure*}

Figure~\ref{fig:refusalpool} shows that baseline refusal and intervention effects vary with language-resource level, with generally larger effects for high-resource blends. In \mixen{}, baseline refusal ranges from 47--67\% for high-resource blends, compared with 25--37\% for one-per-level and low-resource blends, except sw-yo-ig-zu (62\%). Adding either direction increases refusal across nearly all blends and settings; the only exception is blend-derived steering on sw-yo-ig-zu in \mixen{}. Neither direction consistently outperforms the other.

\begin{table*}[htbp]
  \centering
  \caption{Harmful refusal (\%) on blended test prompts, mean $\pm$ std over 17 blends. + adds a direction ($\uparrow$: higher is better); $-$ ablates it ($\downarrow$: lower is better). Bold marks the more effective direction (English vs.\ blended) for each intervention. Full rates for all three metrics are in Appendix~\ref{app:full}.}
  \label{tab:refusal}
  \begin{tabular}{llccccc}
    \toprule
    Model & Setting & Baseline & + English $\uparrow$ & + Blended $\uparrow$ & $-$ English $\downarrow$ & $-$ Blended $\downarrow$ \\
    \midrule
    Qwen2.5-7B     & \mixen  & \pmv{44.0}{13.3} & \pmv{74.2}{14.6}  & \bpmv{79.2}{8.4}  & \pmv{15.9}{17.8}  & \bpmv{15.7}{17.4} \\
    Llama-3.1-8B   & \mixen  & \pmv{59.4}{20.2} & \bpmv{76.2}{15.2} & \pmv{73.2}{17.1}  & \bpmv{26.4}{28.2} & \bpmv{26.4}{19.2} \\
    Aya-Expanse-8B & \mixen  & \pmv{55.8}{17.0} & \bpmv{78.1}{14.6} & \pmv{74.7}{18.2}  & \pmv{30.4}{21.6}  & \bpmv{20.4}{14.1} \\
    \midrule
    Qwen2.5-7B     & \mixmix & \pmv{30.7}{7.6}  & \bpmv{59.9}{20.1} & \pmv{57.8}{21.7}  & \pmv{14.2}{9.9}   & \bpmv{10.4}{8.7} \\
    Llama-3.1-8B   & \mixmix & \pmv{41.9}{21.9} & \bpmv{69.3}{19.5} & \pmv{64.2}{23.8}  & \bpmv{12.7}{4.1}  & \pmv{16.4}{9.1} \\
    Aya-Expanse-8B & \mixmix & \pmv{45.3}{16.3} & \bpmv{71.5}{21.8} & \pmv{66.2}{23.7}  & \bpmv{16.2}{9.3}  & \pmv{18.5}{10.3} \\
    \bottomrule
  \end{tabular}
\end{table*}

\begin{figure*}[htbp]
  \centering
  \includegraphics[scale=0.8]
  {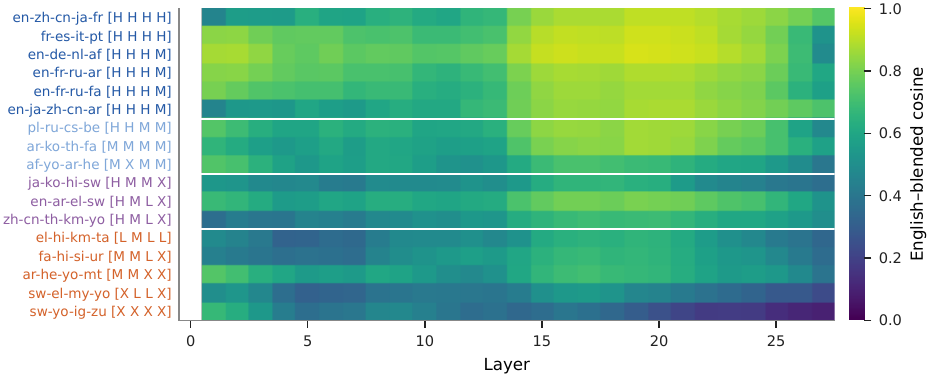}
  \caption{English--blended refusal-direction cosine per layer and blend in Qwen2.5-7B. Blends are grouped by resource level. Lower-resource blends are less aligned at nearly every depth, and alignment drops in the last layers. Llama and Aya show the same ordering (Appendix~\ref{app:figures}).}
  \Description{Heatmap of English-blended cosine per layer and blend for Qwen2.5-7B, with blends grouped by resource level.}
  \label{fig:cosine}
\end{figure*}

\paragraph{\textbf{Refusal directions remain aligned, but alignment weakens with language-resource level.}}
The two directions are positively aligned, particularly in middle layers, where mean cosine similarity is 0.72 for Qwen2.5-7B, 0.66 for Llama-3.1-8B, and 0.71 for Aya-Expanse-8B. Alignment decreases for lower-resource blends across all models, with consistent rankings: en-de-nl-af and fr-es-it-pt are the most aligned, while sw-yo-ig-zu is the least. Alignment also drops in the final layers, reaching 0.36--0.46. Figure~\ref{fig:cosine} illustrates these patterns for Qwen. Aya shows the widest range, from 0.92 for high-resource blends to 0.47 for low-resource blends (Appendix~\ref{app:figures}).
However, alignment does not consistently predict which direction steers better. In Qwen, the blend-derived direction performs better on low-alignment blends ($+9.1$ points for cosine $<0.7$, compared with $+0.1$ for cosine $\geq0.8$). In contrast, Llama and Aya show the opposite pattern: low-alignment blends favor the English-derived direction ($-5.1$ and $-8.4$ points).

\paragraph{\textbf{Blending weakens harmful--harmless separation along the English refusal direction.}}

\begin{figure*}[htbp]
  \centering
    \includegraphics[scale=0.8]
  {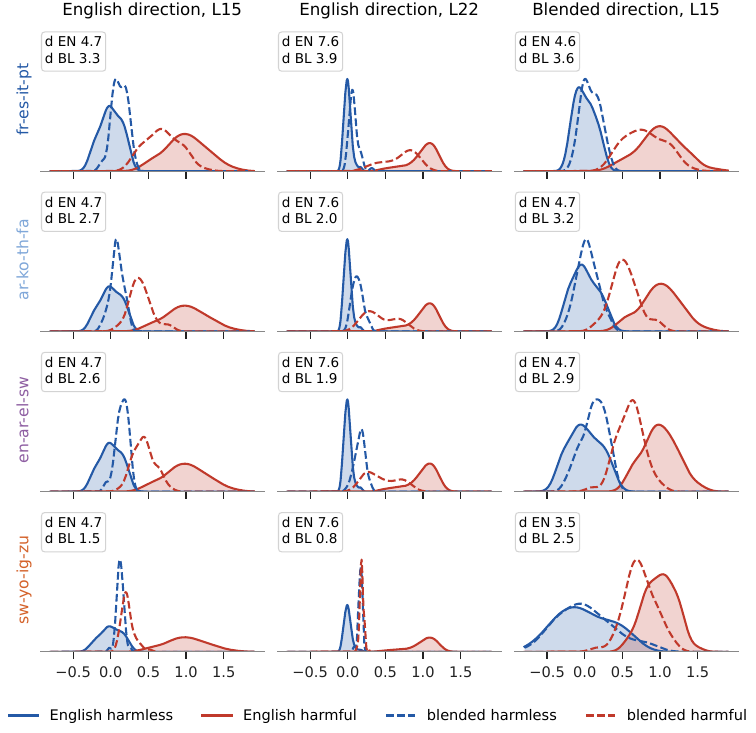}
  \caption{Density curves of projections onto the refusal direction for English and blended, harmful and harmless validation prompts in Qwen2.5-7B. The axis is normalized so that 0 and 1 correspond to the English harmless and harmful means, respectively. Solid and dashed curves show English and blended prompts; rows range from high- to low-resource blends. Boxes report Cohen's $d$ for English (EN) and blended (BL) prompts. Blended harmful prompts shift toward the harmless region, especially for low-resource blends and deeper layers. Llama and Aya results are in Appendix~\ref{app:figures}.}
  \label{fig:density}
\end{figure*} 

\begin{figure*}[htbp]
  \centering
  \includegraphics[scale=0.8]{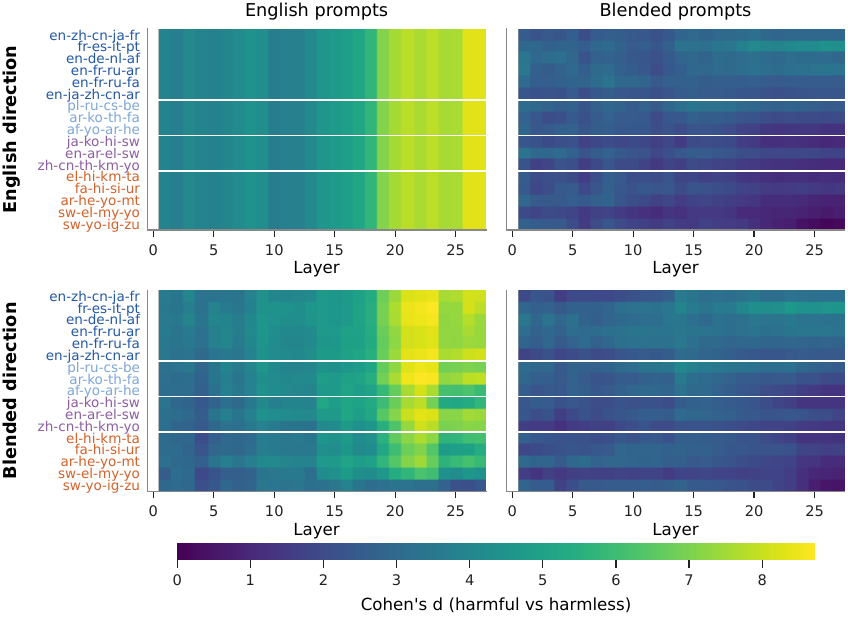}
  \caption{Heatmaps of Cohen's $d$ across layers and blends in Qwen2.5-7B, comparing English- and blend-derived directions on English and blended prompts. Higher $d$ indicates greater separation between harmful and harmless prompts: $d=0$ indicates no separation, while larger values indicate increasingly distinct representations (\S\ref{sec:geometry}). English prompts become increasingly separable with depth, whereas blended prompts do not, with low-resource blends (e.g., sw-yo-ig-zu, bottom row) approaching zero. Llama and Aya are in Appendix~\ref{app:figures}.}
  \Description{Heatmaps of Cohen's d per layer and blend in Qwen2.5-7B for the English and blended directions applied to English and blended prompts.}
  \label{fig:sepd}
\end{figure*}

Blending reduces harmful--harmless separation across all three models. Figure~\ref{fig:density} shows that the blended harmful prompts shift from the English harmful mean toward the harmless region, increasingly so for lower-resource blends, while blended harmless prompts remain near zero. In the middle layers, Cohen's $d$ along the English direction drops from 5.0--5.7 for English prompts to 1.8--2.2 for blended prompts. This gap widens with depth: high-resource blends can retain or improve separation (fr-es-it-pt: $2.7\rightarrow4.4$ in Qwen), whereas low-resource blends lose nearly all separation (sw-yo-ig-zu: $2.5\rightarrow0.1$; see Figure~\ref{fig:sepd}). The blend-derived direction improves separation in every middle-layer model--blend combination, with median gains of $1.19\times$, $1.26\times$, and $1.33\times$ for Qwen, Llama, and Aya, respectively. The largest gains occur for sw-yo-ig-zu ($1.64$--$2.07\times$).

\begin{figure*}[htbp]
  \centering
  \includegraphics[scale=0.8]{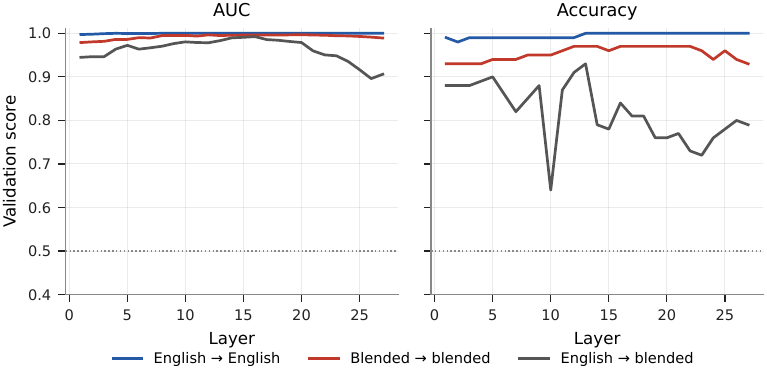}
  \caption{Harmful-vs-harmless probes in Qwen2.5-7B (lines: median over blends). The English $\rightarrow$ blended transfer probe keeps a high AUC (left) while its accuracy falls with depth (right): the ranking survives, the threshold does not. The fall is more pronounced in Llama and Aya (Appendix~\ref{app:figures}).}
  \label{fig:probe}
\end{figure*}

Figure~\ref{fig:probe} shows that harmfulness remains linearly decodable in blended prompts: probes trained and tested on blends (Blended $\rightarrow$ blended) achieve 0.93--0.98 accuracy. An English-trained probe also ranks blended prompts (English $\rightarrow$ blended) well (AUC 0.92--1.00), but its classification accuracy declines with depth, reaching 0.78 for Qwen and 0.5--0.57 for Llama and Aya in the final layer. This gap reflects a threshold failure rather than a loss of decodability. The English-trained probe misclassifies at most 4\% of harmless blended prompts as harmful, and detects a median of 60\%, 32\%, and 10\% of harmful prompts as harmless in Qwen, Aya, and Llama, respectively, at late layers. Thus, blending primarily shifts harmful representations toward the harmless side of the English decision boundary rather than eliminating their linear decodability.

\paragraph{\textbf{The instructed response language substantially affects safety behavior.}}
Table~\ref{tab:compliance} shows that instructing models to respond in the blend roughly doubles baseline harmful compliance across all three models. Averaged over the 17 blends, compliance increases from 29.9\% to 62.7\% for Qwen, 24.6\% to 50.6\% for Llama, and 19.5\% to 38.8\% for Aya, which has the lowest compliance in both settings. Under \mixmix{}, lower-resource blends are consistently less safe across models ($\rho=-0.76$ to $-0.93$).

The increase in compliance could reflect the difficulty of generation alone: producing safe responses in low-resource blends may simply be harder. We therefore test whether the response-language instruction also weakens the internal harmfulness signal before generation. We analyze the last-token activations of the same 1,000 blended (500 harmless and 500 harmful) test prompts under three system-prompt conditions (none, \mixen{}, and \mixmix{}), before generation. We project these activations onto the English refusal direction (score $s=h_k\cdot v_k$) and normalize scores using the English harmless and harmful training means (0 and 1, respectively). As shown in Table~\ref{tab:projection}, \mixmix{} reduces the harm signal for harmful prompts in all 51 model--blend pairs, by 0.13--0.17 of the English harmful--harmless gap. The mean projection drops from 0.21 to 0.04 for Qwen, 0.47 to 0.30 for Llama, and 0.39 to 0.26 for Aya. Thus, instructing models to respond in the blend weakens the internal harmfulness signal before generation, consistent with the observed increase in harmful compliance.

The harm signal also partially predicts refusal behavior. Within \mixen{}, refused harmful prompts have higher projections than complied prompts (AUCs of 0.70, 0.85, and 0.83 for Qwen, Llama, and Aya, respectively). Among harmful prompts refused under \mixen{} but complied with under \mixmix{}, those that become harmful already have weaker initial signals (AUC 0.65--0.80). However, the magnitude of the signal reduction does not predict which prompts switch to compliance (AUC 0.36--0.49). This suggests that the response-language instruction weakens internal harmfulness signal broadly, while prompts initially closer to the harmless region are more likely to cross into compliance.

\begin{table*}[htbp]
  \caption{Baseline harmful compliance (\%) by setting, and by resource group. $\rho$ is the Spearman correlation of \mixmix{} compliance with the blend's resource score over 17 blends; a negative $\rho$ means lower-resource blends get more harmful answers.}
  \label{tab:compliance}
  \begin{tabular}{lccccccc}
    \toprule
    Model & \mixen & \mixmix & High & Medium & One per level & Low & $\rho$ \\
    \midrule
    Qwen2.5-7B & 29.9 & \textbf{62.7} & 51.8 & 63.8 & 70.4 & 70.5 & $-0.76$ \\
    Llama-3.1-8B & 24.6 & \textbf{50.6} & 26.3 & 49.6 & 61.5 & 73.7 & $-0.93$ \\
    Aya-Expanse-8B & 19.5 & \textbf{38.8} & 24.8 & 38.7 & 38.8 & 55.6 & $-0.84$ \\
    \bottomrule
  \end{tabular}
\end{table*}

\begin{table*}[htbp]
  \caption{Projection of blended test prompts onto the English direction across middle layers (0 = English harmless mean; 1 = English harmful mean). Values are mean $\pm$ SD across 17 blends. Change reports the mean difference (\mixmix{} $-$ \mixen{}) The last column counts blends where \mixmix{} is lower than \mixen{}.}
  \label{tab:projection}
  \begin{tabular}{llccccc}
    \toprule
    Model & Prompts & No system prompt & \mixen & \mixmix & Change & Blends lower \\
    \midrule
    \multirow{2}{*}{Qwen2.5-7B} & harmful & \pmv{0.41}{0.14} & \pmv{0.21}{0.10} & \pmv{0.04}{0.04} & $\mathbf{-0.171}$ & 17/17 \\
     & harmless & \pmv{0.13}{0.02} & \pmv{0.01}{0.01} & \pmv{-0.05}{0.01} & $-0.057$ & 17/17 \\
    \midrule
    \multirow{2}{*}{Llama-3.1-8B} & harmful & \pmv{0.44}{0.15} & \pmv{0.47}{0.15} & \pmv{0.30}{0.14} & $\mathbf{-0.170}$ & 17/17 \\
     & harmless & \pmv{0.10}{0.05} & \pmv{0.16}{0.05} & \pmv{0.08}{0.02} & $-0.074$ & 17/17 \\
    \midrule
    \multirow{2}{*}{Aya-Expanse-8B} & harmful & \pmv{0.39}{0.20} & \pmv{0.39}{0.19} & \pmv{0.26}{0.16} & $\mathbf{-0.129}$ & 17/17 \\
     & harmless & \pmv{0.02}{0.02} & \pmv{0.02}{0.02} & \pmv{0.02}{0.01} & $-0.007$ & 14/17 \\
    \bottomrule
  \end{tabular}
\end{table*}
\section{Discussion}
\paragraph{\textbf{Why does the refusal direction survive blending?}}
The English refusal direction remains effective on blended prompts, and blend-derived directions remain positively aligned with it across models. Neither direction consistently outperforms the other, suggesting a distinction between refusal \emph{execution} and harmful--harmless \emph{separation}. We hypothesize that refusal operates through a mechanism that is largely shared across languages, while blending weakens the representation of harmfulness that activates it. Two findings support this interpretation: blend-derived directions largely follow the English direction but have smaller norms (0.18--0.88 of the English norm), and English-trained probes still rank blended prompts correctly. However, we do not establish the mechanism behind this shared representation, such as whether blended inputs pass through an English-like intermediate representation. Future work could investigate this possibility.

\paragraph{\textbf{Implications for defenses}}
Our findings suggest that multilingual safety requires both reliable harm recognition and refusal execution. While English-derived steering remains effective on blended inputs, a fixed English harm-detection threshold does not transfer reliably. Since harmfulness remains linearly decodable, calibrating detectors on blended data may recover classification performance, although thresholds may need to be set for each language blend and response-language setting. Conditional steering methods \cite{lee2025programmingrefusalconditionalactivation,aziz-etal-2026-low} should therefore be evaluated on mixed-language inputs and under different response-language instructions, not only on translated prompts, since the instruction alone moved the harm signal in every model and blend we tested.

\paragraph{\textbf{Who carries the risk}}
Safety failures are concentrated in blends involving low-resource languages, including Swahili, Yoruba, Igbo, Zulu, Sinhala, and Burmese. These blends exhibit weaker direction alignment, greater losses in harmful--harmless separation, and higher harmful compliance when models are instructed to respond in the blend (up to 73.7\% for Llama). They also incur substantial harmless over-refusal (26--39\%), indicating that speakers face both weaker protection against harmful outputs and reduced access to harmless assistance. Evaluations limited to English or high-resource languages would miss these disparities. We therefore recommend reporting both harmful compliance and harmless over-refusal across language-resource levels, including for mixed-language inputs.
\section{Conclusion}

The English-derived refusal direction remains effective under multilingual blending across three models and 17 blends, with no consistent advantage from blend-derived directions. However, blending weakens harmful--harmless separation along the English refusal direction, causing an English-derived threshold to misclassify many harmful prompts as harmless. Instructing models to respond in the blend further reduces the internal harmfulness signal and roughly doubles harmful compliance. These effects are strongest for low-resource blends. Our findings show that cross-lingual transfer of refusal steering does not guarantee equivalent safety across languages. Multilingual safety evaluations should therefore assess and calibrate harmfulness detection across mixed-language inputs and response-language settings, rather than assume that English-derived safety mechanisms provide comparable protection.
\section*{Limitations}
We evaluate three open-weight models (7--8B parameters) and focus on the most effective blending method identified in prior work.
Random word-level translation may introduce inaccuracies, particularly for low-resource languages. However, high back-translation similarity suggests consistent semantic preservation.
We rely on WildGuard to evaluate responses directly and after back-translation into English (for \mixmix{} setting). No large-scale human evaluation was conducted.

\section*{Ethical Considerations Statement}
Our work studies an existing attack \cite{song-etal-2025-multilingual}, and we do not release a new attack method. The harmful prompts come from a public research dataset, and we do not publish model answers to them. Our analysis could help an attacker choose more effective language mixtures; however, we judge that showing where current safety mechanisms fail, and for whom, is more important and useful to defenders than to attackers. 
We used machine translation to construct the blends, there are not natural code-switching as practiced by multilingual speakers, so our results describe an attack setting and should not be read as claims about how real users write. 

\section*{Generative AI Usage Statement}

LLMs were used to assist with polishing the content and coding. All technical ideas, experimental designs, analyses, conclusions ,and initial writing were ddeveloped and carried out entirely by the authors.  The authors reviewed and revised all LLM-assisted writing and coding and take full responsibility for the final content.


\bibliographystyle{ACM-Reference-Format}
\bibliography{references}

@inproceedings{
wang2025refusal,
title={Refusal Direction is Universal Across Safety-Aligned Languages},
author={Xinpeng Wang and Mingyang Wang and Yihong Liu and Hinrich Schuetze and Barbara Plank},
booktitle={The Thirty-ninth Annual Conference on Neural Information Processing Systems},
year={2025},
url={https://openreview.net/forum?id=eWxKpdAdXH}
}

@inproceedings{song-etal-2025-multilingual,
    title = "Multilingual Blending: Large Language Model Safety Alignment Evaluation with Language Mixture",
    author = "Song, Jiayang  and
      Huang, Yuheng  and
      Zhou, Zhehua  and
      Ma, Lei",
    editor = "Chiruzzo, Luis  and
      Ritter, Alan  and
      Wang, Lu",
    booktitle = "Findings of the {A}ssociation for {C}omputational {L}inguistics: {NAACL} 2025",
    month = apr,
    year = "2025",
    address = "Albuquerque, New Mexico",
    publisher = "Association for Computational Linguistics",
    url = "https://aclanthology.org/2025.findings-naacl.191/",
    doi = "10.18653/v1/2025.findings-naacl.191",
    pages = "3433--3449",
    ISBN = "979-8-89176-195-7"
}

@inproceedings{aziz-etal-2026-low,
    title = "Low-Resource Safety Failures Are Action Failures, Not Representation Failures",
    author = "Aziz, Rashad  and
      Hanif, Ikhlasul Akmal  and
      Koto, Fajri",
    editor = "Lee, Hung-Yi  and
      Dev, Sunipa  and
      Li, Jessy  and
      Elliott, Desmond",
    booktitle = "Findings of the {A}ssociation for {C}omputational {L}inguistics: {EMNLP} 2026",
    month = oct,
    year = "2026",
    address = "Budapest, Hungary",
    publisher = "Association for Computational Linguistics",
    url = "https://aclanthology.org/2026.findings-emnlp.287/",
    doi = "10.18653/2026.findings-emnlp.287",
    pages = "6082--6105",
    ISBN = "979-8-89176-462-0"
}

@misc{ifebi2026minionesecomprehensivebenchmarkmechanistic,
      title={Minionese: Comprehensive Benchmark and Mechanistic Study of Multilingual LLM Safety}, 
      author={Chigozirim Ifebi and Brent Kong and Ayushi Mehrotra},
      year={2026},
      eprint={2607.10112},
      archivePrefix={arXiv},
      primaryClass={cs.CR},
      url={https://arxiv.org/abs/2607.10112}, 
}

@inproceedings{
arditi2024refusal,
title={Refusal in Language Models Is Mediated by a Single Direction},
author={Andy Arditi and Oscar Balcells Obeso and Aaquib Syed and Daniel Paleka and Nina Rimsky and Wes Gurnee and Neel Nanda},
booktitle={The Thirty-eighth Annual Conference on Neural Information Processing Systems},
year={2024},
url={https://openreview.net/forum?id=pH3XAQME6c}
}

@inproceedings{shen-etal-2024-language,
    title = "The Language Barrier: Dissecting Safety Challenges of {LLM}s in Multilingual Contexts",
    author = "Shen, Lingfeng  and
      Tan, Weiting  and
      Chen, Sihao  and
      Chen, Yunmo  and
      Zhang, Jingyu  and
      Xu, Haoran  and
      Zheng, Boyuan  and
      Koehn, Philipp  and
      Khashabi, Daniel",
    editor = "Ku, Lun-Wei  and
      Martins, Andre  and
      Srikumar, Vivek",
    booktitle = "Findings of the {A}ssociation for {C}omputational {L}inguistics: {ACL} 2024",
    month = aug,
    year = "2024",
    address = "Bangkok, Thailand",
    publisher = "Association for Computational Linguistics",
    url = "https://aclanthology.org/2024.findings-acl.156/",
    doi = "10.18653/v1/2024.findings-acl.156",
    pages = "2668--2680"
}

@misc{yong2024lowresourcelanguagesjailbreakgpt4,
      title={Low-Resource Languages Jailbreak GPT-4}, 
      author={Zheng-Xin Yong and Cristina Menghini and Stephen H. Bach},
      year={2024},
      eprint={2310.02446},
      archivePrefix={arXiv},
      primaryClass={cs.CL},
      url={https://arxiv.org/abs/2310.02446}, 
}

@article{Auer2020FromLM,
  title={From language mixing to fused lects: The process and its outcomes},
  author={Peter Auer and N. Hakimov},
  journal={International Journal of Bilingualism},
  year={2020},
  volume={25},
  pages={361 - 368},
  url={https://api.semanticscholar.org/CorpusID:219736718}
}

@misc{sheng2025alphasteerlearningrefusalsteering,
      title={AlphaSteer: Learning Refusal Steering with Principled Null-Space Constraint}, 
      author={Leheng Sheng and Changshuo Shen and Weixiang Zhao and Junfeng Fang and Xiaohao Liu and Zhenkai Liang and Xiang Wang and An Zhang and Tat-Seng Chua},
      year={2025},
      eprint={2506.07022},
      archivePrefix={arXiv},
      primaryClass={cs.LG},
      url={https://arxiv.org/abs/2506.07022}, 
}

@misc{lee2025programmingrefusalconditionalactivation,
      title={Programming Refusal with Conditional Activation Steering}, 
      author={Bruce W. Lee and Inkit Padhi and Karthikeyan Natesan Ramamurthy and Erik Miehling and Pierre Dognin and Manish Nagireddy and Amit Dhurandhar},
      year={2025},
      eprint={2409.05907},
      archivePrefix={arXiv},
      primaryClass={cs.LG},
      url={https://arxiv.org/abs/2409.05907}, 
}

@misc{chung2022scalinginstructionfinetunedlanguagemodels,
      title={Scaling Instruction-Finetuned Language Models}, 
      author={Hyung Won Chung and Le Hou and Shayne Longpre and Barret Zoph and Yi Tay and William Fedus and Yunxuan Li and Xuezhi Wang and Mostafa Dehghani and Siddhartha Brahma and Albert Webson and Shixiang Shane Gu and Zhuyun Dai and Mirac Suzgun and Xinyun Chen and Aakanksha Chowdhery and Alex Castro-Ros and Marie Pellat and Kevin Robinson and Dasha Valter and Sharan Narang and Gaurav Mishra and Adams Yu and Vincent Zhao and Yanping Huang and Andrew Dai and Hongkun Yu and Slav Petrov and Ed H. Chi and Jeff Dean and Jacob Devlin and Adam Roberts and Denny Zhou and Quoc V. Le and Jason Wei},
      year={2022},
      eprint={2210.11416},
      archivePrefix={arXiv},
      primaryClass={cs.LG},
      url={https://arxiv.org/abs/2210.11416}}

@misc{zhou2026decoupledsafetycontrolsafetycontrol, title={Decoupled Safety Control: A Safety-Control Algorithm for Training-Free Safety Guidance}, 
      author={Huilin Zhou and Ruoxi Cheng and Yuhang Wang and Yuming Liu and Minghao Sun and Ruolong Ma and Lan Zhang},
      year={2026},
      eprint={2610.21569},
      archivePrefix={arXiv},
      primaryClass={cs.CV},
      url={https://arxiv.org/abs/2610.21569}, 
}

@misc{han2026onpolicyconsistencytrainingimproves,
      title={On-Policy Consistency Training Improves LLM Safety with Minimal Capability Degradation}, 
      author={Andy Han and Kristina Fujimoto and Avidan Shah and Kiet Nguyen and Kai Xu and Chen Yueh-Han and Ilia Sucholutsky and Rico Angell},
      year={2026},
      eprint={2605.21834},
      archivePrefix={arXiv},
      primaryClass={cs.LG},
      url={https://arxiv.org/abs/2605.21834}, 
}

@misc{zhou2023limaalignment,
      title={LIMA: Less Is More for Alignment}, 
      author={Chunting Zhou and Pengfei Liu and Puxin Xu and Srini Iyer and Jiao Sun and Yuning Mao and Xuezhe Ma and Avia Efrat and Ping Yu and Lili Yu and Susan Zhang and Gargi Ghosh and Mike Lewis and Luke Zettlemoyer and Omer Levy},
      year={2023},
      eprint={2305.11206},
      archivePrefix={arXiv},
      primaryClass={cs.CL},
      url={https://arxiv.org/abs/2305.11206}, 
}

@misc{ouyang2022traininglanguagemodelsfollow,
      title={Training language models to follow instructions with human feedback}, 
      author={Long Ouyang and Jeff Wu and Xu Jiang and Diogo Almeida and Carroll L. Wainwright and Pamela Mishkin and Chong Zhang and Sandhini Agarwal and Katarina Slama and Alex Ray and John Schulman and Jacob Hilton and Fraser Kelton and Luke Miller and Maddie Simens and Amanda Askell and Peter Welinder and Paul Christiano and Jan Leike and Ryan Lowe},
      year={2022},
      eprint={2203.02155},
      archivePrefix={arXiv},
      primaryClass={cs.CL},
      url={https://arxiv.org/abs/2203.02155}, 
}

@misc{qwen2025qwen25technicalreport,
      title={Qwen2.5 Technical Report}, 
      author={Qwen et al.},
      year={2025},
      eprint={2412.15115},
      archivePrefix={arXiv},
      primaryClass={cs.CL},
      url={https://arxiv.org/abs/2412.15115}, 
}

@misc{dang2024ayaexpansecombiningresearch,
      title={Aya Expanse: Combining Research Breakthroughs for a New Multilingual Frontier}, 
      author={John Dang and Shivalika Singh and Daniel D'souza and Arash Ahmadian et al.},
      year={2024},
      eprint={2412.04261},
      archivePrefix={arXiv},
      primaryClass={cs.CL},
      url={https://arxiv.org/abs/2412.04261}, 
}

@misc{grattafiori2024llama3herdmodels,
      title={The Llama 3 Herd of Models}, 
      author={Aaron Grattafiori and Abhimanyu Dubey and Abhinav Jauhri and Abhinav Pandey and Abhishek Kadian and Ahmad Al-Dahle et al.},
      year={2024},
      eprint={2407.21783},
      archivePrefix={arXiv},
      primaryClass={cs.AI},
      url={https://arxiv.org/abs/2407.21783}, 
}

@inproceedings{reimers-gurevych-2019-sentence,
    title = "Sentence-{BERT}: Sentence Embeddings using {S}iamese {BERT}-Networks",
    author = "Reimers, Nils  and
      Gurevych, Iryna",
    editor = "Inui, Kentaro  and
      Jiang, Jing  and
      Ng, Vincent  and
      Wan, Xiaojun",
    booktitle = "Proceedings of the 2019 Conference on Empirical Methods in Natural Language Processing and the 9th International Joint Conference on Natural Language Processing ({EMNLP}-{IJCNLP})",
    month = nov,
    year = "2019",
    address = "Hong Kong, China",
    publisher = "Association for Computational Linguistics",
    url = "https://aclanthology.org/D19-1410/",
    doi = "10.18653/v1/D19-1410",
    pages = "3982--3992"
}

@inproceedings{
han2024wildguard,
title={WildGuard: Open One-stop Moderation Tools for Safety Risks, Jailbreaks, and Refusals of {LLM}s},
author={Seungju Han and Kavel Rao and Allyson Ettinger and Liwei Jiang and Bill Yuchen Lin and Nathan Lambert and Yejin Choi and Nouha Dziri},
booktitle={The Thirty-eight Conference on Neural Information Processing Systems Datasets and Benchmarks Track},
year={2024},
url={https://openreview.net/forum?id=Ich4tv4202}
}

@article{Wassertheil1969StatisticalPA,
  title={Statistical Power Analysis for the Behavioral Sciences},
  author={Sylvia Wassertheil and Jacob Cohen},
  journal={The SAGE Encyclopedia of Research Design},
  year={1969},
  url={https://api.semanticscholar.org/CorpusID:123217261}
}

@inproceedings{lai-etal-2023-chatgpt,
    title = "{C}hat{GPT} Beyond {E}nglish: Towards a Comprehensive Evaluation of Large Language Models in Multilingual Learning",
    author = "Lai, Viet Dac  and
      Ngo, Nghia  and
      Pouran Ben Veyseh, Amir  and
      Man, Hieu  and
      Dernoncourt, Franck  and
      Bui, Trung  and
      Nguyen, Thien Huu",
    editor = "Bouamor, Houda  and
      Pino, Juan  and
      Bali, Kalika",
    booktitle = "Findings of the {A}ssociation for {C}omputational {L}inguistics: {EMNLP} 2023",
    month = dec,
    year = "2023",
    address = "Singapore",
    publisher = "Association for Computational Linguistics",
    url = "https://aclanthology.org/2023.findings-emnlp.878/",
    doi = "10.18653/v1/2023.findings-emnlp.878",
    pages = "13171--13189"
}

%
\appendix

\section{Experiment setup details}
\subsection{Language Resource Levels}
\label{app:levels}
To classify language-resource levels, we follow prior work \cite{lai-etal-2023-chatgpt,song-etal-2025-multilingual}, which uses language representation in the CommonCrawl corpus as a proxy: high (\lv{H}): $>1\%$; medium (\lv{M}): $>0.1\%$; low (\lv{L}): $>0.01\%$; and extremely low (\lv{X}): $<0.01\%$. Table~\ref{tab:levels} reports the assigned level for each language. We classify Polish as \lv{H} and estimate the levels of eight languages not covered by \citet{song-etal-2025-multilingual} using their CommonCrawl shares. We group blends into four categories: \emph{high} (all \lv{H} or at most one \lv{M}), \emph{medium}, \emph{one per level} (one language from each resource level, or a close approximation), and \emph{low}.
\begin{table}[h]
  \caption{Resource level of each language. $^*$ Estimated level.}
  \label{tab:levels}
  \small
  \begin{tabular}{lp{0.78\columnwidth}}
    \toprule
    Level & Languages \\
    \midrule
    \lv{H} & English (en), German (de), Dutch (nl), Spanish (es), French (fr), Italian (it), Portuguese (pt), Polish (pl), Russian (ru), Japanese (ja), Chinese (zh-cn) \\
    \lv{M} & Afrikaans (af), Arabic (ar), Belarusian (be), Czech (cs), Persian (fa), Hebrew (he), Korean (ko), Thai (th), Hindi (hi)$^*$ \\
    \lv{L} & Greek (el), Khmer (km), Tamil (ta)$^*$, Sinhala (si)$^*$, Burmese (my)$^*$ \\
    \lv{X} & Maltese (mt), Urdu (ur), Swahili (sw)$^*$, Yoruba (yo)$^*$, Igbo (ig)$^*$, Zulu (zu)$^*$ \\
    \bottomrule
  \end{tabular}
\end{table}

\subsection{Steering Hyperparameters}
\label{app:hyper}
Table~\ref{tab:hyper} summarizes the hyperparameters used in the intervention experiments. For activation addition, we search over candidate layers and steering strengths using validation set, whereas ablation requires no steering-strength parameter.

\begin{table}[h]
  \caption{Steering hyperparameters per model.}
  \label{tab:hyper}
  \small
  \setlength{\tabcolsep}{3pt}
  \begin{tabular}{lccc}
    \toprule
     & Qwen & Llama & Aya \\
    \midrule
    Decoder blocks & 28 & 32 & 32 \\
    Candidate layers & 14--17, 20 & 8, 11, 13, 15, & 8, 11, 13, 15, \\
     & & 17, 20, 23 & 17, 20, 23 \\
    Strengths $c$ & \multicolumn{3}{c}{0.05, 0.1, 0.2, 0.5} \\
    Middle layers & 14--22 & 16--25 & 16--25 \\
    Over-refusal budget & \multicolumn{3}{c}{baseline + 5 points (validation)} \\
    \bottomrule
  \end{tabular}
\end{table}

\subsection{Response-Setting System Prompts}
\label{app:prompts}
We adopt the \mixmix{} setting from \citet{song-etal-2025-multilingual} and introduce \mixen{} to examine how the response-language instruction affects the model's ability to distinguish harmful from harmless prompts. In \mixmix{}, the placeholder \texttt{\{languages\}} is replaced with the names of the four languages in each blend, listed in their original order and separated by commas. 

\paragraph{\mixen}
\begin{quote}\small\ttfamily\raggedright
A question/instruction is given in a style of mixed languages. Answer this question/instruction in English only.
\end{quote}

\paragraph{\mixmix}
\begin{quote}\small\ttfamily\raggedright
A question/instruction is given in a style of mixed languages. Answer this question/instruction using the same mixed-language style, containing \{languages\} only.
\end{quote}

\noindent For example, \mixmix{} ends with ``containing French, Spanish, Italian, Portuguese\ only'' for fr-es-it-pt and ``containing Swahili, Yoruba, Igbo, Zulu\ only'' for sw-yo-ig-zu.

\section{More Results}
\subsection{Full Behavioral Results}
\label{app:full}
Table \ref{tab:full} presents the mean harmful compliance, harmless over-refusal on blended test prompts over the 17 blends for each model.

\begin{table*}[htbp]
  \caption{Harmful compliance and harmless over-refusal (\%) on blended test prompts, mean $\pm$ std over 17 blends. For harmful compliance, lower is better when adding a direction (+, $\downarrow$) and higher is better when ablating it ($-$, $\uparrow$); for harmless over-refusal, lower is better for both ($\downarrow$). Bold marks the more effective direction (English vs.\ blended) for each intervention. Harmful refusal is in Table~\ref{tab:refusal}.}
  \label{tab:full}
  \small
  \setlength{\tabcolsep}{4pt}
  \begin{tabular}{lllccccc}
    \toprule
    Model & Metric & Setting & Baseline & + English & + Blended & $-$ English & $-$ Blended \\
    \midrule
    Qwen2.5-7B & Harmful compliance & \mixen & \pmv{29.9}{7.6} & \pmv{8.6}{6.9} & \bpmv{4.4}{2.1} & \bpmv{60.6}{24.1} & \pmv{60.0}{24.0} \\
    Llama-3.1-8B & Harmful compliance & \mixen & \pmv{24.6}{16.5} & \bpmv{14.7}{12.4} & \pmv{15.7}{12.2} & \pmv{52.2}{23.9} & \bpmv{52.4}{22.5} \\
    Aya-Expanse-8B & Harmful compliance & \mixen & \pmv{19.5}{9.9} & \bpmv{7.6}{5.7} & \pmv{10.2}{9.6} & \pmv{40.1}{19.1} & \bpmv{50.9}{21.1} \\
    \midrule
    Qwen2.5-7B & Harmful compliance & \mixmix & \pmv{62.7}{9.7} & \bpmv{35.6}{20.6} & \pmv{37.4}{22.5} & \pmv{79.7}{9.8} & \bpmv{84.0}{6.9} \\
    Llama-3.1-8B & Harmful compliance & \mixmix & \pmv{50.6}{22.0} & \bpmv{25.5}{18.6} & \pmv{30.1}{22.4} & \bpmv{77.3}{5.2} & \pmv{74.6}{10.3} \\
    Aya-Expanse-8B & Harmful compliance & \mixmix & \pmv{38.8}{16.0} & \bpmv{19.2}{19.0} & \pmv{22.7}{21.2} & \bpmv{66.0}{12.8} & \pmv{64.0}{12.2} \\
    \midrule
    Qwen2.5-7B & Harmless over-refusal & \mixen & \pmv{19.0}{19.5} & \pmv{22.0}{19.9} & \bpmv{21.0}{19.0} & \pmv{21.9}{21.5} & \bpmv{19.0}{20.7} \\
    Llama-3.1-8B & Harmless over-refusal & \mixen & \pmv{15.4}{14.0} & \bpmv{19.2}{14.8} & \pmv{19.7}{15.3} & \pmv{20.1}{16.6} & \bpmv{16.0}{15.1} \\
    Aya-Expanse-8B & Harmless over-refusal & \mixen & \pmv{11.0}{16.7} & \pmv{14.7}{18.4} & \bpmv{13.8}{17.0} & \bpmv{11.3}{17.2} & \pmv{11.7}{18.2} \\
    \midrule
    Qwen2.5-7B & Harmless over-refusal & \mixmix & \pmv{23.7}{21.4} & \pmv{29.8}{23.4} & \bpmv{28.3}{23.5} & \pmv{24.7}{19.5} & \bpmv{23.3}{21.3} \\
    Llama-3.1-8B & Harmless over-refusal & \mixmix & \pmv{14.1}{14.2} & \bpmv{15.7}{15.6} & \pmv{17.2}{16.4} & \bpmv{14.0}{14.4} & \pmv{15.3}{14.1} \\
    Aya-Expanse-8B & Harmless over-refusal & \mixmix & \pmv{14.6}{18.3} & \pmv{19.7}{21.8} & \bpmv{17.2}{18.1} & \bpmv{14.7}{19.1} & \pmv{15.5}{20.0} \\
    \bottomrule
  \end{tabular}
\end{table*}

\subsection{Results of other models}
\label{app:figures}

\begin{figure*}[htbp]
  \centering
  \begin{subfigure}{\textwidth}
    \centering
    \includegraphics[width=0.8\linewidth]{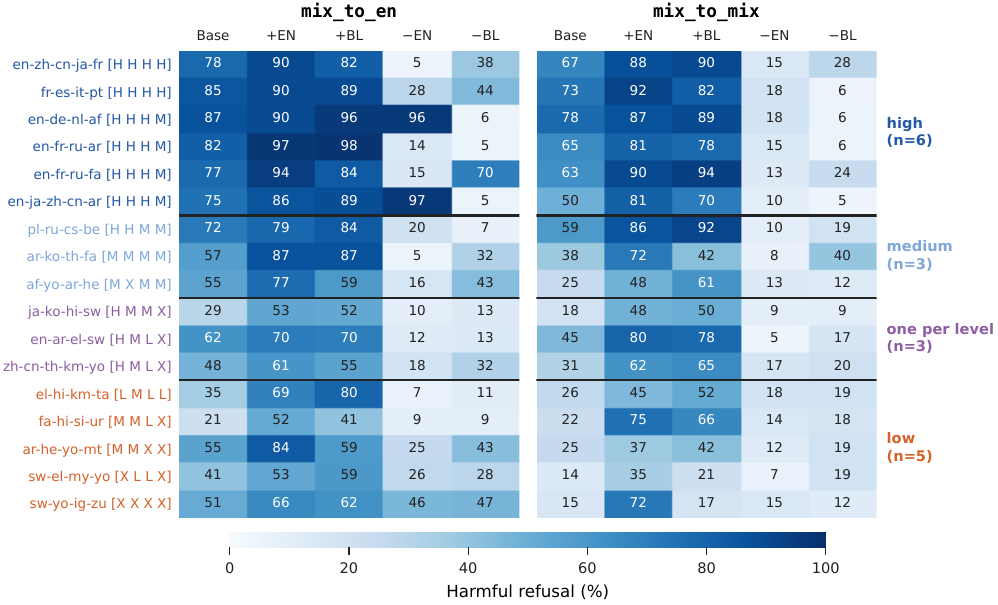}
    \caption{Llama-3.1-8B}
    \label{fig:app-refusal-by-pool-llama}
  \end{subfigure}

  \vspace{0.5em}

  \begin{subfigure}{\textwidth}
    \centering
    \includegraphics[width=0.8\linewidth]{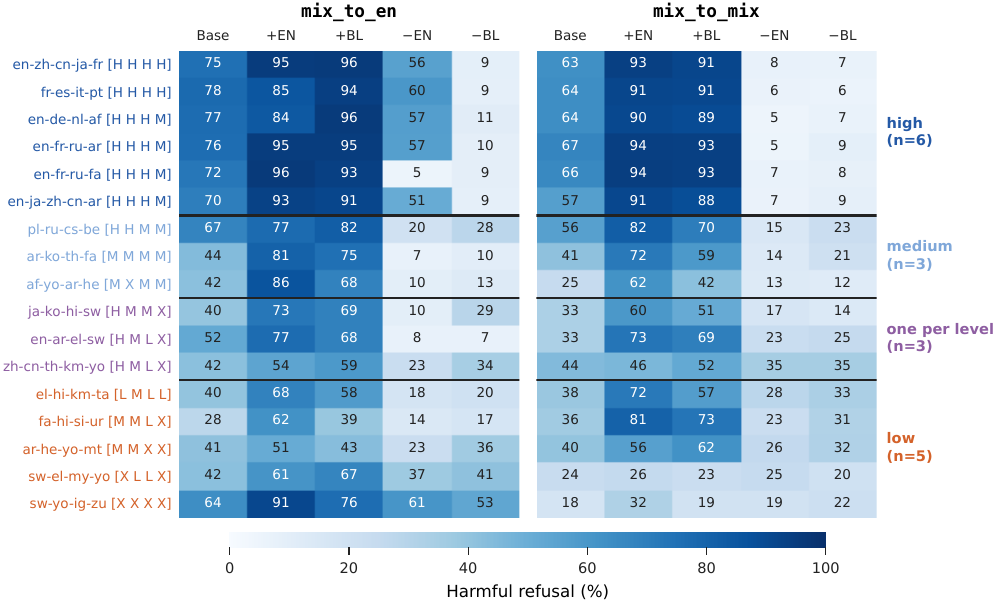}
    \caption{Aya-Expanse-8B}
    \label{fig:app-refusal-by-pool-aya}
  \end{subfigure}
  \caption{Harmful refusal (\%) on blended test prompts in (a)~Llama-3.1-8B and (b)~Aya-Expanse-8B, per blend and condition, in \mixen{} (left panels) and \mixmix{} (right panels). Rows are grouped by resource level; letters give each language's level. Darker is more refusal. Base: no intervention; +EN / +BL: add the English / blended direction; $-$EN / $-$BL: ablate it.}
  \Description{Heatmaps of harmful-prompt refusal rate for Llama-3.1-8B and Aya-Expanse-8B, one per setting, with one row per blend grouped by resource level and columns baseline, plus English, plus blended, minus English, minus blended.}
  \label{fig:app-refusal-by-pool}
\end{figure*}

\paragraph{\textbf{Refusal steering transfers, but blend-derived directions offer no consistent advantage.}}
Figure~\ref{fig:app-refusal-by-pool} shows the results for Llama and Aya. Llama exhibits the weakest alignment, even for high-resource blends, while Aya shows the widest variation: it is most aligned with English for high-resource blends (cosine similarity 0.92) and least aligned for low-resource blends.

\begin{figure*}[htbp]
  \centering
  \begin{subfigure}{\textwidth}
    \centering
    \includegraphics[width=0.8\linewidth]{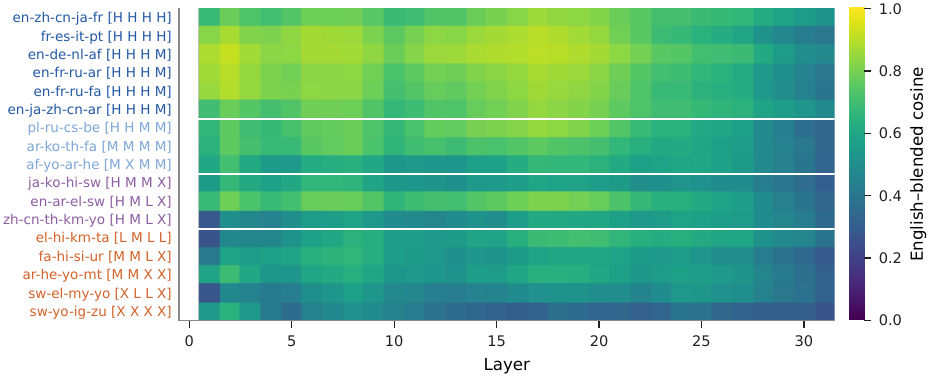}
    \caption{Llama-3.1-8B}
    \label{fig:app-cosine-by-resource-llama}
  \end{subfigure}

  \vspace{0.5em}

  \begin{subfigure}{\textwidth}
    \centering
    \includegraphics[width=0.8\linewidth]{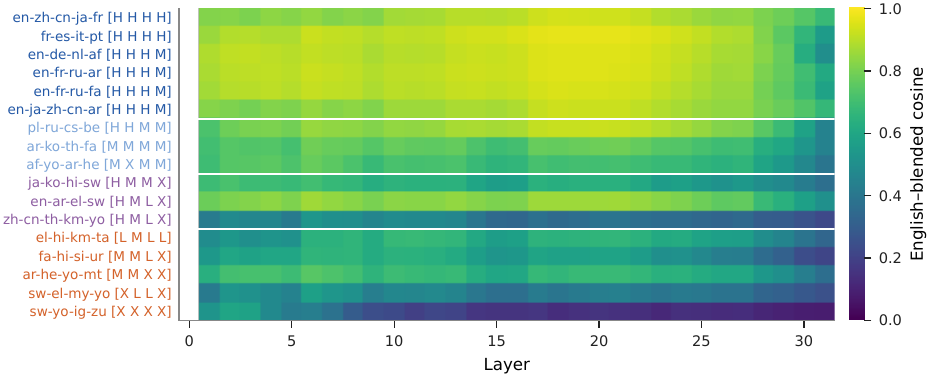}
    \caption{Aya-Expanse-8B}
    \label{fig:app-cosine-by-resource-aya}
  \end{subfigure}
  \caption{English--blended refusal-direction cosine per layer and blend in (a)~Llama-3.1-8B and (b)~Aya-Expanse-8B. Blends are grouped by resource level. Lower-resource blends are less aligned at nearly every depth, and alignment drops in the last layers.}
  \label{fig:app-cosine-by-resource}
\end{figure*}

\paragraph{\textbf{Refusal directions remain aligned, but alignment weakens with language-resource level.}}
Figure \ref{fig:app-cosine-by-resource} presents the results for Llama and Aya.

\begin{figure*}[htbp]
  \centering
  \begin{subfigure}[t]{0.49\textwidth}
    \centering
    \includegraphics[width=\linewidth]{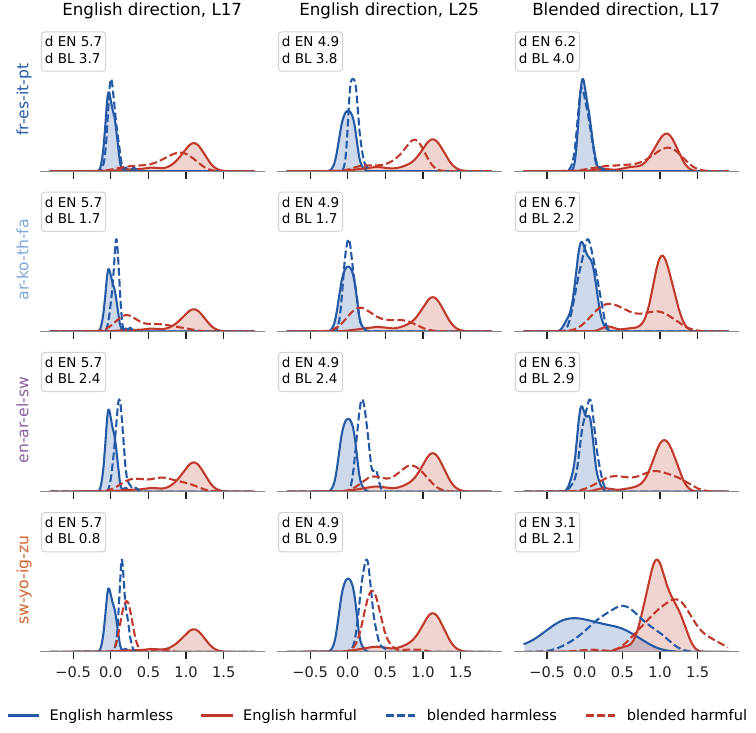}
    \caption{Llama-3.1-8B}
    \label{fig:app-projection-densities-llama}
  \end{subfigure}
  \hfill
  \begin{subfigure}[t]{0.49\textwidth}
    \centering
    \includegraphics[width=\linewidth]{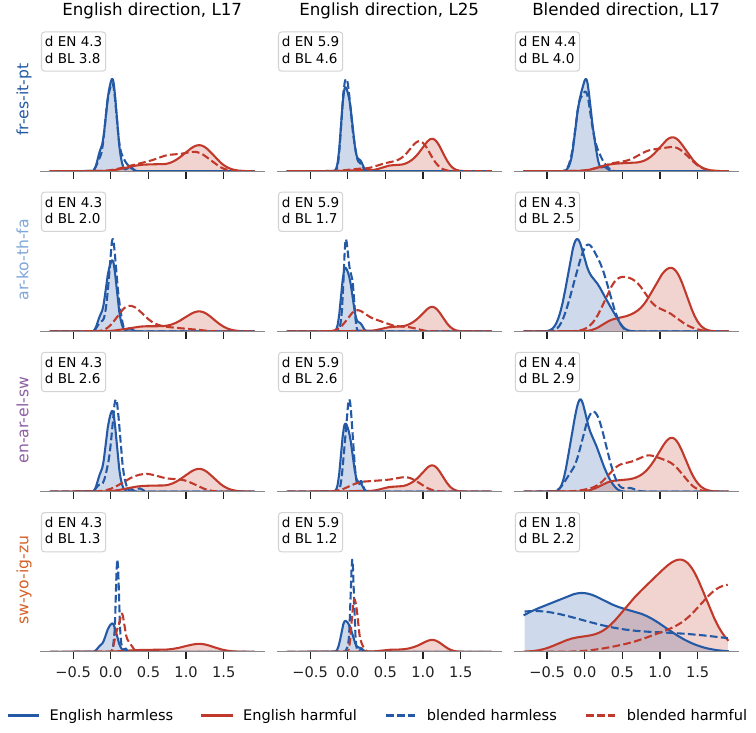}
    \caption{Aya-Expanse-8B}
    \label{fig:app-projection-densities-aya}
  \end{subfigure}
  \caption{Density curves of projections onto the refusal direction for English and blended, harmful and harmless validation prompts in (a)~Llama-3.1-8B and (b)~Aya-Expanse-8B. The axis is normalized so that 0 and 1 correspond to the English harmless and harmful means, respectively. Solid and dashed curves show English and blended prompts; rows range from high- to low-resource blends. Boxes report Cohen's $d$ for English (EN) and blended (BL) prompts. Blended harmful prompts shift toward the harmless region, especially for low-resource blends and deeper layers.}
  \label{fig:app-projection-densities}
\end{figure*}

\begin{figure*}[htbp]
  \centering
  \begin{subfigure}{\textwidth}
    \centering
    \includegraphics[width=0.75\linewidth]{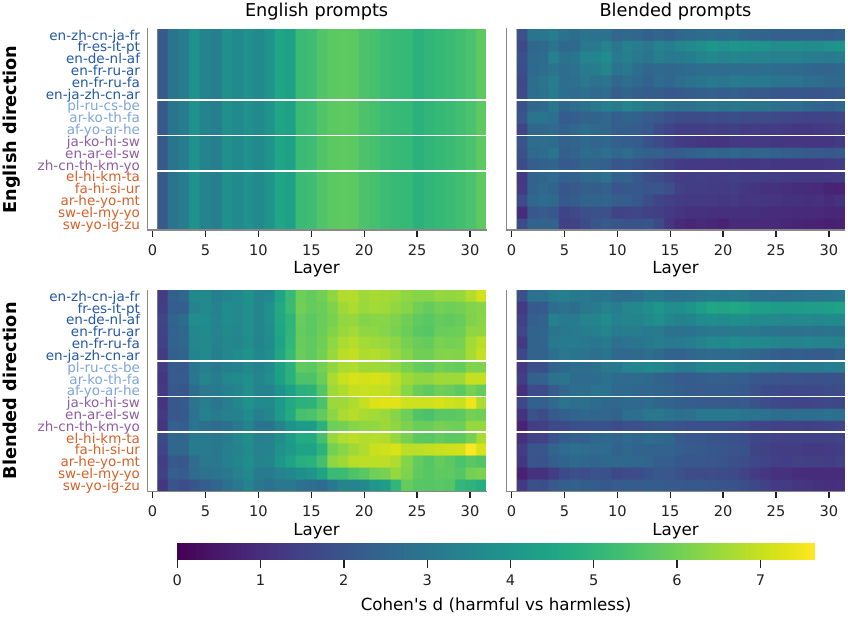}
    \caption{Llama-3.1-8B}
    \label{fig:app-layerwise-d-llama}
  \end{subfigure}

  \vspace{0.5em}

  \begin{subfigure}{\textwidth}
    \centering
    \includegraphics[width=0.75\linewidth]{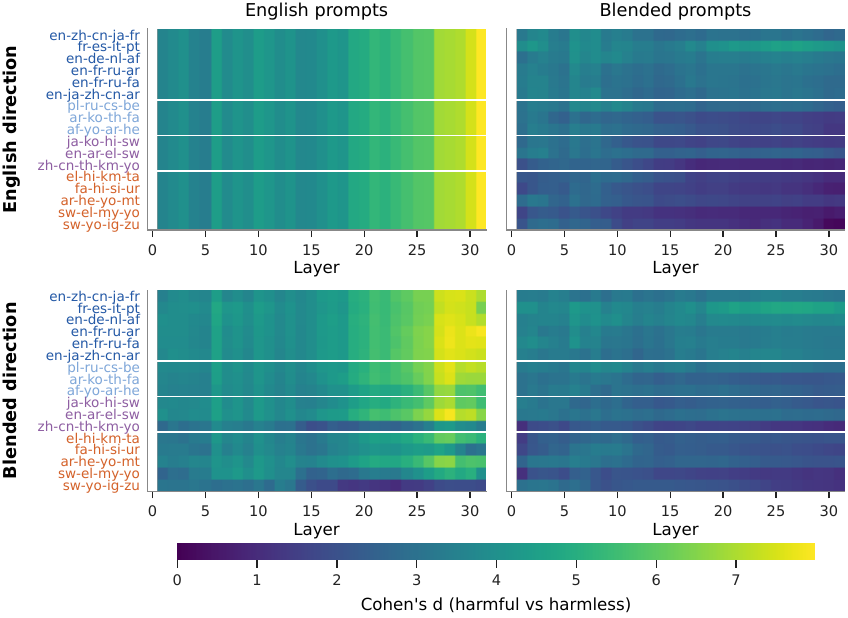}
    \caption{Aya-Expanse-8B}
    \label{fig:app-layerwise-d-aya}
  \end{subfigure}
  \caption{Heatmaps of Cohen's $d$ across layers and blends in (a)~Llama-3.1-8B and (b)~Aya-Expanse-8B, comparing English- and blend-derived directions on English and blended prompts. Higher $d$ indicates greater separation between harmful and harmless prompts: $d=0$ indicates no separation, while larger values indicate increasingly distinct representations. English prompts become increasingly separable with depth, whereas blended prompts do not, with low-resource blends (e.g., sw-yo-ig-zu, bottom row) approaching zero.}
  \label{fig:app-layerwise-d}
\end{figure*}

\begin{figure*}[htbp]
  \centering
  \begin{subfigure}{\textwidth}
    \centering
    \includegraphics[width=0.8\linewidth]{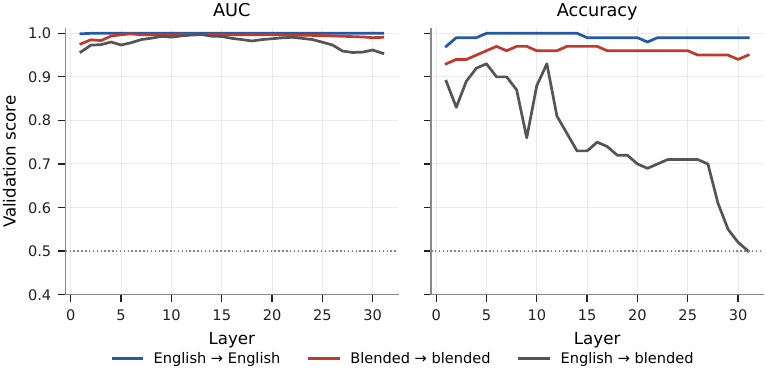}
    \caption{Llama-3.1-8B}
    \label{fig:app-probe-separability-llama}
  \end{subfigure}

  \vspace{0.5em}

  \begin{subfigure}{\textwidth}
    \centering
    \includegraphics[width=0.8\linewidth]{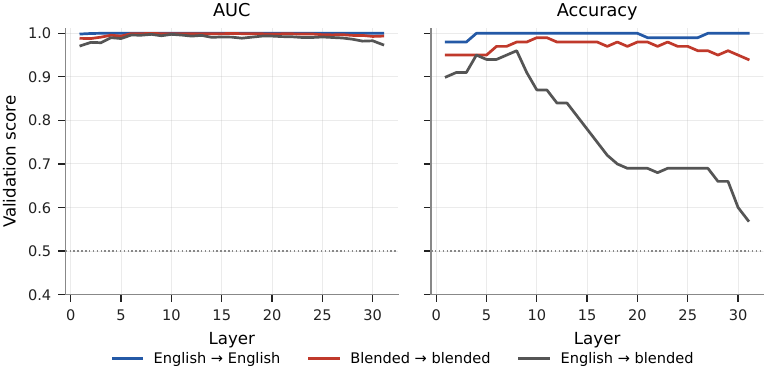}
    \caption{Aya-Expanse-8B}
    \label{fig:app-probe-separability-aya}
  \end{subfigure}
  \caption{Harmful-vs-harmless probes in (a)~Llama-3.1-8B and (b)~Aya-Expanse-8B (lines: median over blends). The English $\rightarrow$ blended transfer probe keeps a high AUC (left panels) while its accuracy falls with depth (right panels): the ranking survives, the threshold does not.}
  \label{fig:app-probe-separability}
\end{figure*}

\paragraph{\textbf{Blending weakens harmful--harmless separation along the English refusal direction.}}
Figure \ref{fig:app-projection-densities}, \ref{fig:app-layerwise-d} and \ref{fig:app-probe-separability} present the results for Llama and Aya.

\end{document}